\documentclass{article}
\usepackage{iclr2027_conference,times}

\usepackage{amsmath,amssymb}
\usepackage{booktabs}
\usepackage{graphicx}
\usepackage{xcolor}
\usepackage{hyperref}
\usepackage{url}
\usepackage{fontawesome5}
\definecolor{projectpurple}{HTML}{7030A0}
\hypersetup{colorlinks=true,linkcolor=black,citecolor=black,urlcolor=projectpurple}

\newcommand{\method}{PointSplatV2}
\newcommand{\PAR}[1]{\vspace{0.35em}\noindent\textbf{#1.}}

\newcommand{\tref}[1]{Tab.~\ref{#1}}
\newcommand{\Tref}[1]{Table~\ref{#1}}

\newcommand{\fref}[1]{Fig.~\ref{#1}}
\newcommand{\Fref}[1]{Figure~\ref{#1}}
\newcommand{\sref}[1]{Sec.~\ref{#1}}

\usepackage{colortbl}
\usepackage{xcolor}
\usepackage{color}

\definecolor{colorfirst}{rgb}{.866,.945, 0.831} %
\definecolor{colorsecond}{rgb}{1, 0.98, 0.83} %
\definecolor{colorthird}{rgb}{0.76, 0.87, 0.92} %

\definecolor{mylightblue}{RGB}{150,170,210}

\newcommand{\cellfirst}{\cellcolor{colorfirst}}
\newcommand{\cellsecond}{\cellcolor{colorsecond}}

\title{\method{}: Query-Based Feed-Forward\\ 4D Gaussian Reconstruction}

\iclrfinalcopy
\usepackage{caption}
\makeatletter
\def\@maketitle{\vbox{\hsize\textwidth\centering{\LARGE\bfseries\@title\par}\vskip 14pt{\large Yujie Guo$^{1,2,*}$, Lingteng Qiu$^{2,*,\ddagger}$, Yihui Yang$^{1}$, Yudong Jin$^{1}$,\\ Rui Peng$^{1,2,\dagger}$, Zilong Dong$^{2}$, Xiaowei Zhou$^{1,\dagger}$\par}\vskip 8pt {\small $^1$ State Key Laboratory of CAD\&CG, Zhejiang University\\ $^2$ Alibaba Token Hub, Alibaba Group\\ $*$ Equal contribution. $\ddagger$ Project Lead. $\dagger$ Corresponding authors.\par}\vskip 5pt {\small \faGlobe\ Project Page: \href{https://aigc3d.github.io/PointSplatV2}{https://aigc3d.github.io/PointSplatV2}\par}\vskip 12pt}}
\makeatother

\begin{document}

\maketitle
\fancyhead{}
\renewcommand{\headrulewidth}{0pt}
\begin{center}
\vspace{-7mm}
\includegraphics[width=0.98\linewidth]{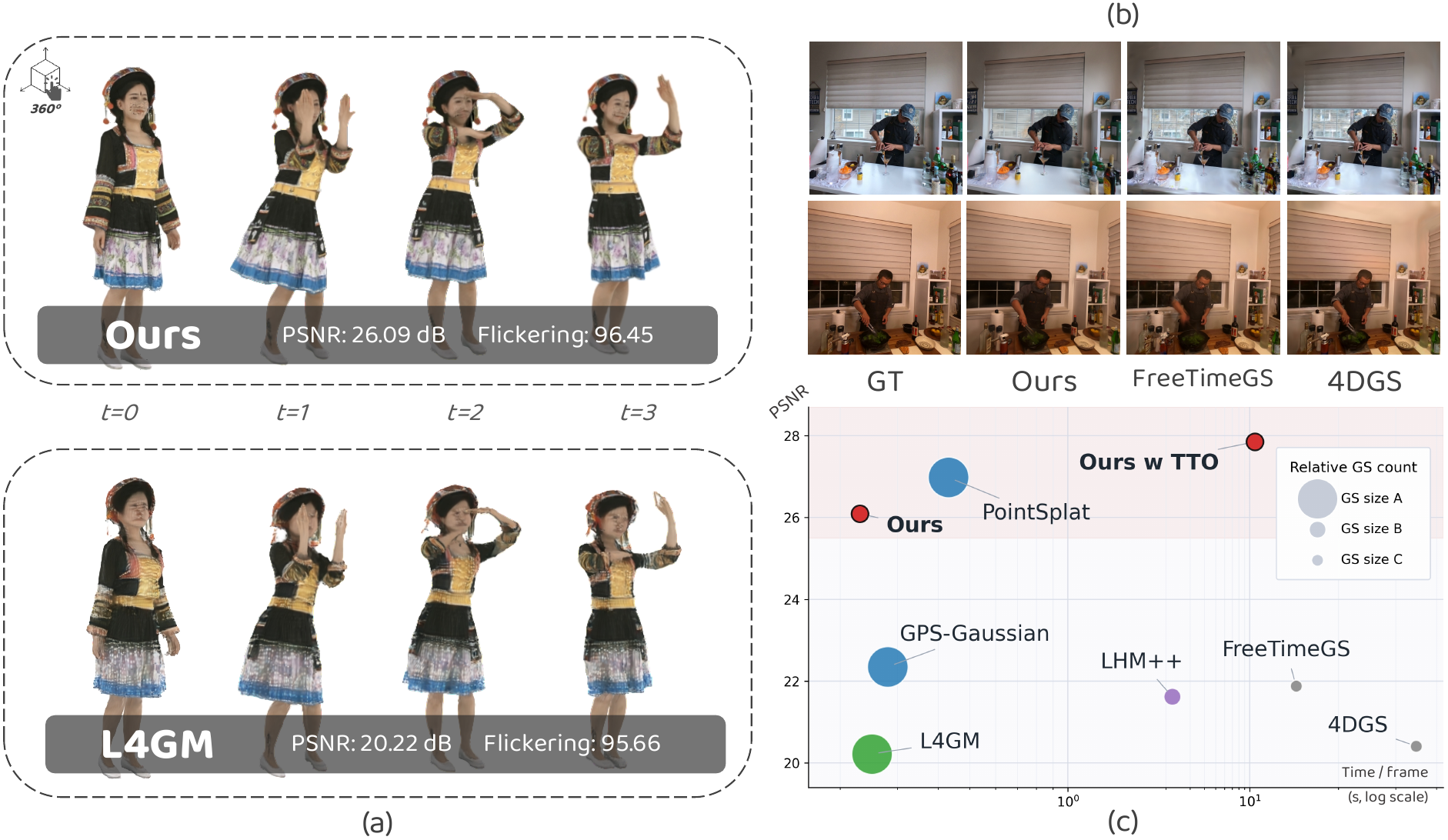}
\captionof{figure}{\textbf{Comparisons with Gaussian reconstruction baselines.} (a) Feed-forward 4D comparison with L4GM. (b) Qualitative comparison with optimization-based methods. (c) Runtime--quality--compactness trade-off across baseline families.}
\label{fig:teaser}
\end{center}

\begin{abstract}
On-the-fly dynamic reconstruction is crucial for real-time spatial computing and immersive applications, requiring 4D representations that render stably from free viewpoints. Existing feed-forward methods rapidly reconstruct scenes by predicting Gaussian representations aligned with individual input observations, such as views or timesteps. This observation-wise discrete prediction prevents them from directly consolidating multi-view and temporal observations into a shared continuous, compact 4D representation, resulting in temporal flickering and redundant Gaussian primitives. Conversely, optimization-based methods achieve spatiotemporal consistency and compactness, but their costly per-scene optimization limits low-latency applications. To bridge this gap, we introduce \method{}, a query-based feed-forward framework for reconstructing 4D Gaussians. Given multi-view temporal observations, \method{} first uses a multi-view image encoder to construct a latent field from the input frames. It then builds key-spatiotemporal queries that sparsely yet completely cover the spatial projection of the 4D scene at a key timestep. Each query then aggregates features from this latent field via cross-attention and directly decodes a 4D Gaussian representation. This simple yet effective formulation gathers temporal observations onto shared queries to avoid dense per-frame discrete prediction, and lets the continuous representation render stably across time. To extend this formulation to longer sequences, we introduce the Boundary-Aware Sequential Training (BAST) strategy, which enforces temporal coherence at sequence interfaces. Experiments show that \method{} outperforms the evaluated feed-forward 4D baseline in quality and compactness at low latency.
\end{abstract}

\section{Introduction}\label{sec:introduction}

Efficient dynamic scene reconstruction is a critical step toward real-time spatial computing, enabling systems to reconstruct and render dynamic environments with low latency. Central to this goal is the creation of compact and temporally consistent scene representations, which support applications ranging from immersive telepresence and volumetric video to free-viewpoint content creation.

To meet these rigorous requirements, particularly for capturing complex dynamic variations, offline 4D reconstruction methods~\cite{yang2023gs4d,xu2024longvolcap,wang2025freetimegs}, such as FreeTimeGS~\citep{wang2025freetimegs}, construct continuous and temporally coherent 4D scene representations by per-scene optimization. However, this paradigm inherently requires hours of computation, making it unsuitable for low-latency, on-the-fly reconstruction.

Driven by strict low-latency demands, recent feed-forward 3D Gaussian reconstruction methods~\cite{charatan23pixelsplat,chen2024mvsplat,xu2024depthsplat,zheng2024gpsgaussian,gslrm2024,xu2024grm,tang2024lgm} bypass costly per-scene optimization by predicting explicit 3D representations directly from images. Among them, PointSplat~\cite{guo2026pointsplat} performs feed-forward prediction in 3D space, but still processes dynamic inputs frame by frame. Feed-forward 4D methods~\cite{ren2024l4gm,xu20254dgt,lin2025dgslrm} further extend this paradigm to dynamic scenes. However, most methods predict Gaussian representations still aligned with individual input observations, such as a particular timestep or viewpoint. This observation-wise discrete prediction prevents direct consolidation of repeated multi-view and temporal observations into a shared continuous 4D representation, causing temporal flickering and redundant primitives.

In this work, we present \textbf{\method{}}, a query-based feed-forward framework for sparse-view 4D Gaussian reconstruction (\fref{fig:teaser}). Our key idea is to query the 4D representation through its spatial projection at a key timestep. Given a synchronized multi-view video chunk, we first encode all input frames and views into a 3D latent field. We then construct key-spatiotemporal queries that are sparse yet complete, using a 3D visual hull at the middle timestep and DA3 depth at the first timestep. These queries describe the complete projection of the 4D scene, rather than a union of projections from each input frame. Each query then aggregates multi-frame, multi-view features from the latent field using a simple cross-attention mechanism, gathering temporal observations onto the shared support before prediction. Finally, a 4D Gaussian decoder directly predicts 4D Gaussian primitives parameterized following FreeTimeGS~\citep{wang2025freetimegs}, representing a continuous 4D scene.
This query-based formulation offers two key advantages. First, sparse queries replace redundant observation-wise Gaussian predictions and concentrate computation on geometrically supported locations for efficient reconstruction. Second, the shared 4D prediction is rendered at each target time, allowing for temporal consistency.

However, applying the short-chunk predictor independently across a long sequence can still yield incompatible renderings at chunk boundaries. We therefore introduce \emph{Boundary-Aware Sequential Training} (BAST), which jointly trains consecutive chunk predictions and enforces rendering consistency on their overlapping frames. BAST exposes the model to the boundary conditions encountered during long-sequence prediction while preserving feed-forward inference.

We evaluate \method{} on DNA-Rendering and Neural3DV, covering both human-centric dynamic captures and general dynamic multi-view scenes. Compared with the strongest feed-forward 4D baseline, \method{} achieves superior quality and compactness while preserving low latency; it also attains comparable rendering quality with feed-forward 3D methods while markedly improving compactness and speed. These results demonstrate a favorable trade-off among reconstruction quality, efficiency, and representation compactness.

In summary, our main contributions are as follows:
\begin{itemize}
  \item We introduce \method{}, a query-based feed-forward framework that reconstructs a continuous and compact 4D Gaussian representation from sparse multi-view videos, replacing redundant discrete predictions per source view or timestep with key-spatiotemporal queries.
  \item We propose Boundary-Aware Sequential Training (BAST), a training strategy that jointly supervises consecutive chunks and uses overlap-rendering consistency to stabilize long-sequence prediction.
  \item Extensive experiments on human-centric and general dynamic scenes show that \method{} outperforms the evaluated feed-forward 4D baseline in quality and compactness, achieves rendering quality comparable to that of strong feed-forward 3D reconstruction methods, and substantially improves their compactness and inference speed.
\end{itemize}

\section{Related Work}\label{sec:related_work}

\subsection{Optimization-based Dynamic Reconstruction}
Optimization-based dynamic reconstruction fits time-varying representations from dense input views. NeRF-based methods~\cite{park2021nerfies, park2021hypernerf, li2022neural3dvideosynthesis, peng2023implicit} optimize neural or radiance representations per sequence, while plane-based methods~\cite{kplanes2023,Cao2023HEXPLANE} reduce training and inference cost. Recent explicit 4D Gaussian methods~\cite{yang2023gs4d,li2024stg,Wu_2024_CVPR,xu2024longvolcap,wang2025freetimegs,wu2026atgs,cho20264dscaffold} improve rendering and temporal modeling, but their sequence-specific fitting still requires hours and is unsuitable for low-latency applications.
We adopt FreeTimeGS's 4D Gaussian parameterization as an output representation, while replacing sequence-specific fitting with a feed-forward framework.

\subsection{Feed-forward 3D Reconstruction}
Feed-forward 3D reconstruction predicts an explicit scene representation directly from images, avoiding per-scene optimization. Early generalizable view synthesis methods~\cite{wang2021ibrnet,lin2022enerf,lin2023im4d} use radiance-field or image-based rendering networks to aggregate multi-view observations, but their implicit representations remain expensive to render or adapt for compact transmission.
The emergence of 3D Gaussian Splatting~\cite{kerbl3Dgaussians} has shifted this line of work toward explicit Gaussian prediction. Recent methods~\cite{charatan23pixelsplat,zheng2024gpsgaussian,chen2024mvsplat, xu2024depthsplat, gslrm2024, xu2024grm, tang2024lgm,ziwen2025llrm} regress 3D Gaussian maps from sparse views in a single forward pass.
{AnchorSplat~\cite{zhang2026anchorsplat} predicts 3D Gaussians on anchors derived from geometric priors, while C3G~\cite{an2026c3g} uses learned tokens to predict compact Gaussians; both focus on static 3D scene reconstruction.}
PointSplat~\cite{guo2026pointsplat} performs reconstruction directly in 3D space, but processes input videos frame by frame, leaving temporal observations separate. For human-centric applications, LHM methods~\cite{qiu2025lhm} further use parametric body priors. These methods either target static scenes or, in dynamic settings, predict Gaussian sets aligned with individual observations at discrete timesteps. In contrast, \method{} aggregates temporal observations with sparse queries and decodes a continuous 4D representation.

\subsection{Feed-forward 4D Reconstruction}
Feed-forward 4D reconstruction predicts time-varying representations from video without per-scene optimization. 4DGT~\cite{xu20254dgt} and DGS-LRM~\cite{lin2025dgslrm} demonstrate generalizable dynamic reconstruction from monocular videos, but extending such architectures to multi-view inputs faces substantial memory costs.
{TokenGS~\cite{ren2026tokengs} uses learnable Gaussian tokens for both static and dynamic reconstruction. Its learned queries do not use explicit geometric anchors and face difficulty recovering accurate geometry for novel-view synthesis.}
Most closely related, L4GM~\cite{ren2024l4gm} predicts a separate 3D Gaussian map for each frame of synchronized sparse-view video. This observation-aligned discrete output does not directly consolidate temporal observations onto shared 4D support. In contrast, \method{} uses sparse query tokens to decode a continuous, compact 4D representation.

\begin{figure*}[t]
  \centering
  \includegraphics[width=\textwidth]{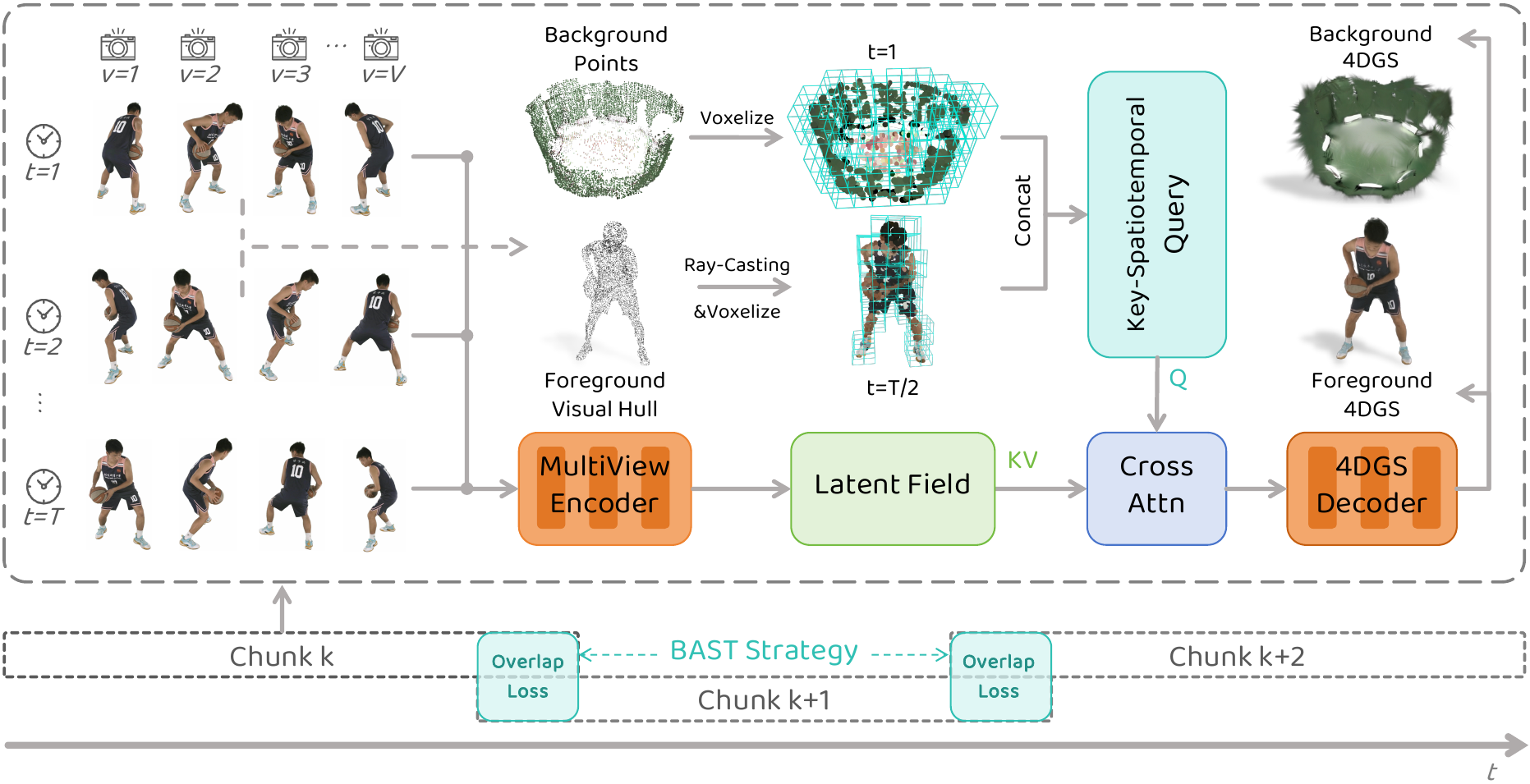}
  \vspace{-0.2in}
  \caption{\textbf{Overview of \method{}.}
  Given a synchronized multi-view video chunk, we first encode all frames into a latent field. We then construct key-spatiotemporal queries that are sparse yet complete, using ray-casted and voxelized foreground visual hull and voxelized background points. Each query then aggregates features from the latent field using a cross-attention mechanism. Finally, a 4D Gaussian decoder directly predicts 4DGS primitives using separate heads. BAST supervises overlapping renderings from consecutive chunks to stabilize long-sequence prediction.}
  \label{fig:pipeline}
  \vspace{-0.1in}
\end{figure*}

\section{Methodology}\label{sec:method}

We consider feed-forward 4D reconstruction from calibrated, synchronized sparse-view videos. Let $\mathcal{C}_k=\{I_{k,t}^{v}\mid t=1,\ldots,T,\ v=1,\ldots,V\}$ be a temporal chunk with $V$ input views, and let $\bar{t}_k$ denote its middle timestep. The overview of \method{} is illustrated in Figure~\ref{fig:pipeline}. We introduce the output parameterization in \sref{sec:preliminary}, then describe the latent field~\sref{sec:latent_field}, key-spatiotemporal query construction~\sref{sec:query_construction}, decoder~\sref{sec:free_time_gaussian_decoder}, and Boundary-Aware Sequential Training in \sref{sec:bast}.

\subsection{Preliminary}
\label{sec:preliminary}
FreeTimeGS represents dynamic scenes as a collection of 4D Gaussians.
Specifically, each primitive is defined by a 4D mean $\mu \in \mathbb{R}^4$, a 3D scale $s \in \mathbb{R}^3$, a rotation quaternion $r \in \mathbb{R}^4$, an opacity $\alpha \in \mathbb{R}$, and SH coefficients $h \in \mathbb{R}^m$, where $m$ denotes the number of SH bases.
Each Gaussian is assigned a velocity vector $\mathbf{v} \in \mathbb{R}^3$ and a temporal variance $\sigma_t \in \mathbb{R}$ to model temporal dynamics and visibility.
Given a target timestamp $t$, each primitive is marginalized to a 3D Gaussian before rasterization, and the 3D position of the Gaussian at time $t$ is computed as:
\begin{equation}
    \mu_x(t) = \mu_x + \mathbf{v} \cdot (t - \mu_t),
\end{equation}
where $\mu_x$ and $\mu_t$ represent the 3D position and time mean of the Gaussian, respectively, and its effective opacity is modulated by a Gaussian temporal kernel:
\begin{equation}
  \alpha(t)=
  \alpha \exp\left(-\frac{(t-\mu_t)^2}{2\sigma_t^2}\right).
\end{equation}

\subsection{Latent Field Construction}
\label{sec:latent_field}

We first extract image features given multi-view frames to construct the latent field.
For each timestep $t$, we use the Depth Anything 3~\cite{depthanything3} (DA3) feature encoder to obtain dense multi-view features and geometric predictions.
Specifically, the backbone provides a list of multi-scale features extracted from $N$ different layers, denoted as $\{\mathbf{h}_{k,t}^{v,(n)}\}_{n=1}^N$.
These multi-scale features are upsampled to the input resolution, concatenated across layers, and projected into the transformer dimension through a gated linear unit (GLU)~\cite{dauphin2017languagemodelinggatedconvolutional}, producing the mapped feature $\phi_{k,t,p}^{v}$ for patch $p$:
\begin{equation}
  \phi_{k,t,p}^{v} = \operatorname{GLU}\left(\operatorname{Linear}\left(\operatorname{Concat}_{n=1}^{N}\left(\operatorname{Upsample}\left(\mathbf{h}_{k,t,p}^{v,(n)}\right)\right)\right)\right).
\end{equation}
In parallel, we build a posed image token by concatenating the RGB patch and its Pl{\"u}cker ray:
\begin{equation}
  \psi_{k,t,p}^{v} = \operatorname{Concat}(\text{RGB}_{k,t,p}^{v}, \text{Ray}_{k,t,p}^{v}).
\end{equation}
We also encode the normalized timestamp $\tau_{k,t}\in[0,1]$ with a sinusoidal timestep embedding following~\cite{ho2020denoisingdiffusionprobabilisticmodels}:
\begin{equation}
  e_{k,t} = \operatorname{Sinusoidal}(\tau_{k,t}).
\end{equation}
The posed image token and timestep embedding are projected to the same transformer dimension as $\phi_{k,t,p}^{v}$ before fusion. The final chunk-wise latent field is obtained by summing these aligned components and is used as the latent field for the decoder:
\begin{equation}
  \mathbf{f}_{k,t,p}^{v}
  =
  \phi_{k,t,p}^{v}
  +
  P_{\mathrm{pose}}\left(\psi_{k,t,p}^{v}\right)
  +
  P_{\mathrm{time}}\left(e_{k,t}\right).
\end{equation}

This construction of the latent field $\mathbf{F}_k$ keeps multi-view features, low-level appearance features, camera geometry, and temporal position in the same latent space before any key-spatiotemporal query is decoded.

\subsection{Key-Spatiotemporal Query Construction}
\label{sec:query_construction}
To avoid dense per-frame or per-view Gaussian prediction, we construct a sparse set of key-spatiotemporal queries guided by geometric proxies, which are subsequently decoded into the final FreeTimeGS representation.
Specifically, we explicitly decouple the processing of foreground and background regions using estimated masks. A key-spatiotemporal query is defined as a spatial point together with its temporal anchor, i.e., $q_{k,i}^{d}=\left(\mathbf{x}_{k,i}^{d}, t_{k}^{d}\right)$ with $d\in\{\mathrm{fg},\mathrm{bg}\}$.
We use the middle timestep for the foreground and the initial timestep (relative time $1$) for the background. Under the indexing $t=1,\ldots,T$, their local and chunk-level temporal anchors are
\begin{equation}
  \begin{aligned}
    t_{\mathrm{fg}}&=\left\lceil\frac{T}{2}\right\rceil,
    & t_{\mathrm{bg}}&=1,\\
    t_k^{\mathrm{fg}}&=t_{k,t_{\mathrm{fg}}},
    & t_k^{\mathrm{bg}}&=t_{k,t_{\mathrm{bg}}}.
  \end{aligned}
\end{equation}
For the foreground, we construct a dense visual hull from calibrated multi-view masks at $t_{\mathrm{fg}}$. We then cast rays through foreground pixels from all views and use a voxel-accelerated ray query to retain their nearest valid intersections with the hull, following~\cite{guo2026pointsplat}:
\begin{equation}
  \begin{aligned}
    \mathcal{V}_{k}^{\mathrm{fg}}
    &= \operatorname{VisualHull}
    \left(\{M_{k,t_{\mathrm{fg}}}^{v},\Pi^{v}\}_{v=1}^{V}\right),
    & \mathcal{R}_{k}^{\mathrm{fg}}
    &= \left\{\mathbf{r}_{k,t_{\mathrm{fg}},p}^{v}\mid
    M_{k,t_{\mathrm{fg}}}^{v}(p)=1,\ v=1,\ldots,V\right\},\\
    \mathcal{P}_{k}^{\mathrm{fg}}
    &= \operatorname{Ray-Casting}
    \left(\mathcal{V}_{k}^{\mathrm{fg}},\mathcal{R}_{k}^{\mathrm{fg}}\right),
    & \mathcal{Q}_{k}^{\mathrm{fg}}
    &= \left\{(\mathbf{x},t_k^{\mathrm{fg}})\mid
    \mathbf{x}\in\operatorname{Voxelize}
    \left(\mathcal{P}_{k}^{\mathrm{fg}}\right)\right\}.
  \end{aligned}
\end{equation}
Here, $\mathbf{r}_{k,t_{\mathrm{fg}},p}^{v}$ denotes the camera ray of foreground pixel $p$ in view $v$.
For the background, we leverage the DA3 depth maps at the initial timestep. By unprojecting and voxelizing them, we establish a coarse geometric prior. Background queries are uniformly sampled from this prior using voxelization to ensure sparsity while maintaining coverage of the background region:
\begin{equation}
  \mathcal{P}_{k}^{\mathrm{bg}}
  = \operatorname{Voxelize}
  \left(
  \bigcup_{v=1}^{V}
  \operatorname{Unproject}(D_{k,t_{\mathrm{bg}}}^{v},\Pi^{v})
  \right),
  \qquad
  \mathcal{Q}_{k}^{\mathrm{bg}}
  = \operatorname{Sample}
  \left\{(\mathbf{x},t_k^{\mathrm{bg}})\mid
  \mathbf{x}\in\mathcal{P}_{k}^{\mathrm{bg}}\right\}.
\end{equation}

These two domain-specific sequences are then concatenated to form a unified key-spatiotemporal query sequence for the $k$-th chunk:
\begin{equation}
    \mathcal{Q}_k=\operatorname{Concat}\left(\mathcal{Q}^{\mathrm{fg}}_k,\mathcal{Q}^{\mathrm{bg}}_k\right).
\end{equation}
This design makes the query set sparse yet complete: the foreground visual hull covers the dynamic subject, while DA3 depth provides geometric support for background regions. It also allows foreground and background query tokens to be processed efficiently while sharing a unified latent space during the decoding stage.

\subsection{4DGS Decoder}
\label{sec:free_time_gaussian_decoder}

The 4DGS decoder turns the unified query sequence into a chunk-level 4DGS representation.
Each query coordinate is lifted to the transformer dimension by a sinusoidal positional encoding followed by an MLP projection, and the resulting query token gathers evidence from the chunk-wise latent field $\mathbf{F}_k$ through cross-attention:
\begin{equation}
  \mathcal{Q}^{\mathrm{feat}}_k =
  \operatorname{CrossAttn}(\mathcal{Q}_k, \mathbf{F}_k),
\end{equation}
where $\mathcal{Q}^{\mathrm{feat}}_k$ denotes the `Query w/ Feature' sequence.
This sequence is then processed by a 4-layer Transformer decoder to exchange information among queries:
\begin{equation}
  \mathcal{Q}^{\mathrm{dec}}_k =
  \operatorname{Transformer}^{(4)}(\mathcal{Q}^{\mathrm{feat}}_k).
\end{equation}

For each decoded query feature $\mathcal{Q}^{\mathrm{dec}}_{k,i}$, a 4DGS head predicts a residual 4D mean and the other attributes of $K$ primitives:
\begin{equation}
  \hat g_{i,j}^{d}
  = \operatorname{Linear}^{d}\left(\mathcal{Q}^{\mathrm{dec}}_{k,i}\right)
  =
  \left(
  \Delta\mu_{i,j},s_{i,j},r_{i,j},\alpha_{i,j},h_{i,j},\mathbf{v}_{i,j},\sigma_{i,j}
  \right),
  \quad j=1,\ldots,K,\ d\in\{\mathrm{fg},\mathrm{bg}\}.
\end{equation}
where $\Delta\mu_{i,j}\in\mathbb{R}^4$ and the final 4D mean is obtained by adding the predicted residual to its query anchor, $\mu_{i,j}^{d}=q_{k,i}^{d}+\Delta\mu_{i,j}$, so the geometric support established by query construction is preserved during decoding.
Here, $s_{i,j}\in\mathbb{R}^3$ and $r_{i,j}\in\mathbb{R}^4$ are the scale and rotation, $\alpha_{i,j}\in\mathbb{R}$ is the opacity, $h_{i,j}\in\mathbb{R}^m$ is the SH coefficient vector, and $\mathbf{v}_{i,j}\in\mathbb{R}^3$ and $\sigma_{i,j}\in\mathbb{R}$ are the linear velocity and temporal variance in FreeTimeGS.
The foreground and background heads are separate heads with the same architecture, and they decode tokens from the corresponding query sets with different velocity ranges.
Their outputs are merged to form the final 4D scene representation.
Unlike a decoder that produces an independent 3D representation at every time, these heads directly predict a continuous 4D representation whose spatiotemporal attributes can be rendered at different times.

\subsection{Boundary-Aware Sequential Training}\label{sec:bast}
Training proceeds in two stages. Stage~1 trains the feed-forward predictor on single chunks with direct supervision on rendered target views.
Let $\hat{I}_{t}^{v}$ be the rendered image at target time $t$ and view $v$.
The reconstruction loss is
\begin{equation}
  \mathcal{L}_{\mathrm{rec}} =
  \lambda_1
  \left\|\hat{I}_{t}^{v}-I_{t}^{v}\right\|_1
  +
  \lambda_{\mathrm{lpips}}
  \mathrm{LPIPS}(\hat{I}_{t}^{v}, I_{t}^{v})
  .
\end{equation}

For longer sequences, however, independent chunk supervision can still produce incompatible renderings at chunk boundaries.
Stage~2 therefore introduces Boundary-Aware Sequential Training (BAST), which fine-tunes the Stage-1 model by supervising overlapping temporal regions covered by neighboring chunks.
BAST trains on batches of $M$ consecutive chunks $\{\mathcal{C}_k,\ldots,\mathcal{C}_{k+M-1}\}$.
Let $\Omega_j$ denote the target times shared by chunks $j$ and $j+1$.
For the same time and view, both chunks should render compatible images:
\begin{equation}
  \mathcal{L}_{\mathrm{BAST}} =
  \lambda_{\mathrm{BAST}}
  \sum_{j=k}^{k+M-2}
  \sum_{t\in\Omega_j,v}
  \left\|
  \hat{I}_{j,t}^{v}-
  \hat{I}_{j+1,t}^{v}
  \right\|_2^2.
\end{equation}
BAST does not require the two chunks to predict identical Gaussian sets; it only encourages their rendered outputs to agree where they describe the same observed time.
The final training objective is
\begin{equation}
  \mathcal{L}_{\mathrm{train}} =
  \mathcal{L}_{\mathrm{rec}}+
  \mathcal{L}_{\mathrm{BAST}}.
\end{equation}

\PAR{Optional Test-Time Optimization}
We optionally refine the predictions for long sequences at test time. Starting from the predicted cross-chunk 4DGS, test-time optimization~(TTO) uses the same image reconstruction loss on input views and the same BAST consistency loss on shared target times between neighboring chunks. This refinement supervises the predicted 4DGS across chunks without using held-out novel-view targets.

\section{Experiments}
\label{sec:experiments}

\begin{table*}[t]
\vspace{-2mm}
\caption{\textbf{Quantitative comparison on the DNA-Rendering test set.}
Metrics are evaluated on the masked dynamic foreground using 8 input views at $512\times512$ resolution across all 150 frames. GS/chunk counts foreground primitives; Time/frame is the per-frame reconstruction latency in seconds.
{$E_{\mathrm{mc}}$ is motion-compensated error of the predicted image.} \colorbox{colorfirst}{Green} and \colorbox{colorsecond}{yellow} cells indicate the best and second-best results.}
  \label{tab:dna_dynamic_only_quality}
  \centering
  \setlength{\tabcolsep}{2pt}
  \resizebox{\linewidth}{!}{%
  \begin{tabular}{llccccccc}
    \toprule
    Method & Type & PSNR $\uparrow$ & SSIM $\uparrow$ & LPIPS $\downarrow$ & Flickering $\uparrow$ & {$E_{\mathrm{mc}}\downarrow$} & GS/chunk $\downarrow$ & Time/frame (s) $\downarrow$ \\
    \midrule
    4DGS~\cite{yang2023gs4d} & Optimization-based & 20.41 & 0.741 & 0.243 & 95.82 & {0.0438} & - & 34.64 \\
    FreeTimeGS~\cite{wang2025freetimegs} & Optimization-based & 21.88 & 0.751 & 0.259 & 96.85 & {0.0355} & - & 14.84 \\
    GPS-Gaussian~\cite{zheng2024gpsgaussian} & Feed-forward 3D & 22.35 & 0.797 & 0.172 & 95.05 & {0.0278} & 816k & 0.28 \\
    PointSplat~\cite{guo2026pointsplat} & Feed-forward 3D & \cellsecond 26.98 & \cellsecond 0.885 & \cellfirst \textbf{0.083} & 96.10 & {0.0280} & 284k & 0.43 \\
    L4GM~\cite{ren2024l4gm} & Feed-forward 4D & 20.22 & 0.758 & 0.256 & 95.66 & {0.0399} & 524k & \cellsecond 0.25 \\
    {TokenGS~\cite{ren2026tokengs}} & {Feed-forward 4D} & {23.90} & {0.803} & {0.144} & \cellfirst {\textbf{96.98}} & {0.0422} & \cellsecond {82k} & {0.91} \\
    Ours & Feed-forward 4D & 26.09 & 0.861 & \cellsecond 0.094 & 96.45 & \cellsecond {0.0250} & \cellfirst \textbf{77k} & \cellfirst \textbf{0.23} \\
    Ours w TTO & Feed-forward 4D + TTO & \cellfirst \textbf{27.85} & \cellfirst \textbf{0.895} & 0.096 & \cellsecond 96.86 & \cellfirst {\textbf{0.0250}} & \cellfirst \textbf{77k} & 11.09 \\
    \bottomrule
  \end{tabular}%
  }
\vspace{-5mm}
\end{table*}

\subsection{Experimental Setup}
\label{sec:experimental_setup}

\noindent\textbf{Datasets.}
We evaluate our method on the DNA-Rendering~\cite{cheng2023dnarendering} and Neural 3D Video (Neural3DV)~\cite{li2022neural3dvideosynthesis} datasets. For DNA-Rendering, we construct two evaluation protocols: a dynamic-only region evaluation using foreground masks and a full-image evaluation incorporating background content. Following prior work~\cite{jin2025diffuman4d,guo2026pointsplat}, we designate 16 sequences as the test set. Neural3DV comprises general dynamic multi-view scenes and is evaluated exclusively under the full-image protocol. The train-test splits follow~\cite{wang2025freetimegs}. We train our model separately on each dataset, using its train-test split for evaluation.

\noindent\textbf{Baselines.} For DNA-Rendering dynamic regions, we compare with 4DGS~\cite{yang2023gs4d}, FreeTimeGS~\cite{wang2025freetimegs}, GPS-Gaussian~\cite{zheng2024gpsgaussian}, PointSplat~\cite{guo2026pointsplat}, L4GM~\cite{ren2024l4gm}, {and TokenGS~\cite{ren2026tokengs}}. For full-image rendering on DNA-Rendering and Neural3DV, we compare with FreeTimeGS, 4DGS, and L4GM{, and TokenGS}; GPS-Gaussian and PointSplat are not designed for full-image general dynamic scenes. Since L4GM was originally trained with 4 views, 8 timesteps, and $256\times256$ images, we adapt it separately on each dataset under our training protocol. {TokenGS is also fine-tuned using 8 input views under matched data and training conditions.} Other baselines use original implementations. In the dynamic-region protocol, all methods use the same BiRefNet~\cite{zheng2024birefnet} masks.

\noindent\textbf{Metrics.}
To assess rendering quality, we report PSNR, SSIM, and LPIPS. Moreover, we adopt the Temporal Flickering score in VBench~\cite{huang2024vbench} to measure temporal stability of rendered videos (higher is better). {We also report the GT-relative motion-compensated error $E_{\mathrm{mc}}=\operatorname{mean}_{\mathrm{valid}}|e_{t+1}-\operatorname{warp}(e_t,F^{\mathrm{ref}}_{t+1\to t})|$ (lower is better), where $e_t$ is the reconstruction error and $F^{\mathrm{ref}}_{t+1\to t}$ is backward optical flow estimated from GT frames using RAFT-Large.} To evaluate representation efficiency, we report the average number of Gaussian primitives required to represent a temporal chunk~(GS/chunk) and reconstruction latency per frame, computed as the total wall-clock reconstruction time of a sequence divided by its number of frames (details in \sref{sec:runtime}). Runtimes are measured on NVIDIA H20 hardware. \emph{Ours} runtime includes the full pipeline in \sref{sec:method}.

\noindent\textbf{Implementation Details.}
The encoder is initialized with the DA3-B backbone weights. The query number is adaptive to the occupied volume; on DNA-Rendering, the foreground visual hull yields approximately $5$k queries per chunk on average, which decode into about $77$k foreground Gaussians with $K=16$ primitives per query. Training follows the two-stage schedule in \sref{sec:bast}. Full architecture, optimization, sequential-inference, and TTO settings are provided in \sref{sec:supp_implementation}.

\vspace{-2mm}

\subsection{Dynamic-Region Results on DNA-Rendering}
\label{sec:dynamic_only_rendering}

\begin{figure}
    \centering
    \vspace{-0mm}
    \includegraphics[width=0.95\linewidth]{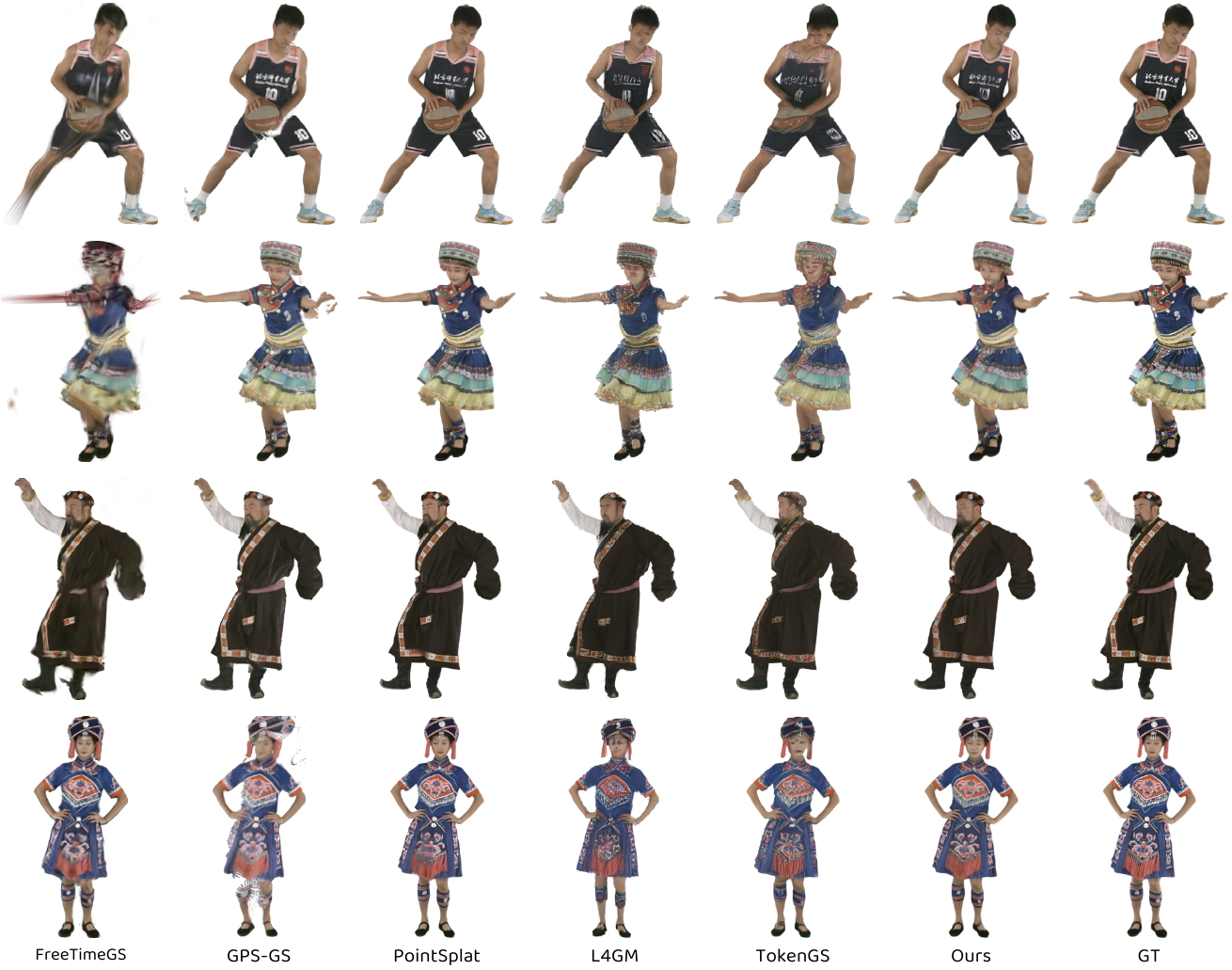}
    \vspace{-0.05in}
    \caption{\textbf{Qualitative comparison of dynamic regions on DNA-Rendering.} To facilitate a clear evaluation of moving content, backgrounds are masked out. Our method recovers sharper high-frequency details and maintains better structural integrity under sparse-view constraints.}
    \vspace{-0.18in}
    \label{fig:comparison_wo_bg}
\end{figure}

\Tref{tab:dna_dynamic_only_quality} presents a quantitative comparison of rendering quality, temporal stability, representation compactness, and runtime, focusing exclusively on the masked dynamic foreground in the DNA-Rendering test set. GS/chunk measures the number of foreground Gaussian primitives used for one temporal chunk, reflecting the compactness gained by sharing primitives across frames. Corresponding qualitative results are shown in \Fref{fig:comparison_wo_bg}. For all methods, we use 8 input views at $512\times512$ resolution for reconstruction and evaluate novel view synthesis on the remaining 40 target views. We also report the optional test-time optimization results described in \sref{sec:bast}.

PointSplat is spatially comparable to \method{}, whereas \method{} yields higher temporal stability ($96.45$ vs.\ $96.10$), uses $3.7\times$ fewer foreground primitives, and has $1.9\times$ lower latency. Relative to L4GM, \method{} gains $5.87$~dB PSNR, $0.103$ SSIM, and $0.162$ LPIPS, with lower flickering, fewer primitives, and lower latency: L4GM exchanges temporal features but still emits independent per-frame 3D Gaussian maps rather than shared 4D primitives. FreeTimeGS and 4DGS score high on flickering but are visibly blurrier. {TokenGS relies on learned queries that struggle to predict accurate geometry, leading to poorer novel-view synthesis results.}

\subsection{Results on General Dynamic Scenes}
\label{sec:full_image_rendering}

\begin{figure}[!t]
    \centering
    \includegraphics[width=0.99\linewidth]{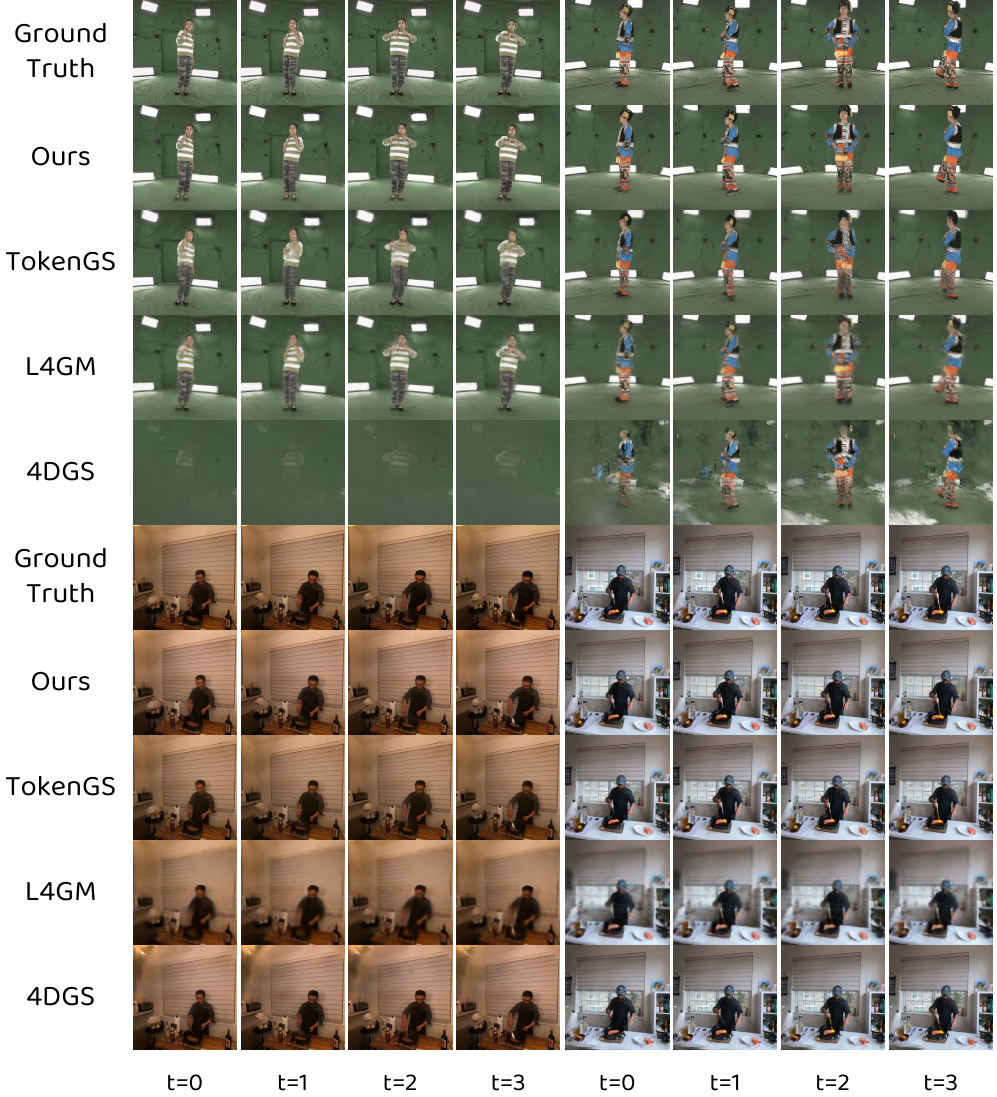}
    \caption{\textbf{Full-image comparisons on dynamic scenes.} \method{} preserves motion details and sharp structures better than over-smoothed L4GM and optimization-based baselines.}
    \vspace{-2mm}
    \label{fig:time_slice}
\end{figure}

\begin{table*}[t!]
\caption{\textbf{Full-image quantitative results on DNA-Rendering and Neural3DV.}
Metrics are evaluated on full-frame images at $512\,\times\,512$ resolution using 8 input views. Time/frame denotes per-frame reconstruction latency. }
  \label{tab:full_image_quality}
  \centering
  \setlength{\tabcolsep}{2pt}
  \resizebox{\linewidth}{!}{%
  \begin{tabular}{lcccccccccccc}
    \toprule
    & \multicolumn{6}{c}{DNA-Rendering} & \multicolumn{6}{c}{Neural3DV} \\
    \cmidrule(lr){2-7}\cmidrule(lr){8-13}
    Method & PSNR $\uparrow$ & SSIM $\uparrow$ & LPIPS $\downarrow$ & Flickering $\uparrow$ & {$E_{\mathrm{mc}}\downarrow$} & Time/frame (s) $\downarrow$ & PSNR $\uparrow$ & SSIM $\uparrow$ & LPIPS $\downarrow$ & Flickering $\uparrow$ & {$E_{\mathrm{mc}}\downarrow$} & Time/frame (s) $\downarrow$ \\
    \midrule
    FreeTimeGS & 14.86 & 0.793 & 0.535 & \cellsecond 99.89 & {0.00415} & 17.80 & 24.43 & 0.900 & 0.221 & \cellsecond 99.94 & {0.00543} & 12.32 \\
    4DGS & 16.46 & 0.750 & 0.487 & 99.55 & {0.00534} & 89.68 & 26.34 & 0.887 & 0.177 & 99.87 & {0.00559} & 42.36 \\
    L4GM & 23.37 & 0.814 & 0.463 & 99.43 & {0.00775} & \cellfirst \textbf{0.25} & 23.31 & 0.674 & 0.525 & 99.86 & {0.00606} & \cellfirst \textbf{0.25} \\
    {TokenGS} & {23.76} & {0.817} & \cellfirst {\textbf{0.263}} & {99.88} & {0.00717} & {0.91} & {25.83} & {0.825} & {0.141} & {99.90} & {0.00672} & \cellsecond {0.91} \\
    Ours & \cellsecond 24.08 & \cellsecond 0.825 & 0.308 & 99.44 & \cellfirst {\textbf{0.00240}} & \cellsecond 0.65 & \cellsecond 28.55 & \cellsecond 0.902 & \cellsecond 0.096 & 99.30 & \cellsecond {0.00110} & 1.28 \\
    Ours w TTO & \cellfirst \textbf{25.44} & \cellfirst \textbf{0.852} & \cellsecond 0.269 & \cellfirst \textbf{99.90} & \cellsecond {0.00285} & 14.90 & \cellfirst \textbf{31.03} & \cellfirst \textbf{0.937} & \cellfirst \textbf{0.086} & \cellfirst \textbf{99.98} & \cellfirst {\textbf{0.00075}} & 18.28 \\
    \bottomrule
  \end{tabular}%
  }
\vspace{-9mm}
\end{table*}

\Tref{tab:full_image_quality} and \Fref{fig:time_slice} report full-image quality and runtime on DNA-Rendering and Neural3DV. Optimization-based methods often overfit sparse inputs; their high Flickering scores can coincide with smooth, detail-loss renderings. Although adapted L4GM is fastest, it is less sharp and trails \method{} on all spatial metrics for both datasets. {Our method achieves strong full-image reconstruction quality and practical latency, while TTO further improves reconstruction. Across both protocols in \tref{tab:dna_dynamic_only_quality} and \tref{tab:full_image_quality}, our non-TTO model has lower $E_{\mathrm{mc}}$ than the baselines.}

\subsection{Ablation Study}
\label{sec:ablation_study}

\begin{table}[t]
  \caption{\textbf{Ablation of proposed components on the foreground region of DNA-Rendering.} {Query alternatives use a matched Gaussian budget and training setting.}}
  \label{tab:ablation}
  \centering
  \setlength{\tabcolsep}{3pt}
  \resizebox{\columnwidth}{!}{%
  \begin{tabular}{@{}lcccc@{}}
    \toprule
    Variant & PSNR $\uparrow$ & LPIPS $\downarrow$ & Flickering $\uparrow$ & GS/chunk $\downarrow$ \\
    \midrule
    All-frame hull union & 20.68 & 0.213 & 96.22 & 153k \\
    {DA3 per-pixel depth queries} & 20.22 & 0.230 & 96.09 & 901k \\
    No BAST fine-tuning {(Stage-1)} & 23.85 & 0.123 & 96.21 & \textbf{77k} \\
    {Stage-1 + finetuning w/o BAST loss} & {24.68} & {0.110} & {96.34} & {\textbf{77k}} \\
    {Per-frame queries (matched budget)} & {24.55} & {0.123} & {96.83} & {\textbf{77k}} \\
    {DA3-depth queries (matched budget)} & {22.73} & {0.153} & {\textbf{97.03}} & {\textbf{77k}} \\
    {Learnable queries (matched budget)} & {21.94} & {0.159} & {96.80} & {\textbf{77k}} \\
    {Per-frame 3DGS output} & {\textbf{26.17}} & {0.099} & {96.21} & {308k} \\
    Ours & 26.09 & \textbf{0.094} & 96.45 & \textbf{77k} \\
    \bottomrule
  \end{tabular}%
  }
  \vspace{-3mm}
\end{table}

{\Tref{tab:ablation} studies query construction, training, and output parameterization.}
The full model uses middle-frame foreground visual-hull queries and initial-frame background DA3-depth queries.
\emph{All-frame hull union} replaces the compact foreground queries with visual-hull points pooled across all input frames, testing temporal key selection.
{\emph{DA3 per-pixel depth queries} removes foreground/background query decoupling and constructs pixel-aligned queries by back-projecting DA3 per-pixel depth, testing domain-specific geometric support.}
\emph{No BAST fine-tuning} evaluates the Stage-1 checkpoint under the same inference window, testing overlap consistency supervision.
{To isolate BAST, we continue Stage-1 training for 100k steps with multi-chunk inputs but without the BAST loss. BAST improves reconstruction quality and temporal stability over this matched-step alternative. We also compare our queries with per-frame and DA3-depth queries under a matched Gaussian budget and training setting. Our queries achieve better reconstruction quality than both alternatives. Keeping the DA3 backbone, inputs, training data and schedule, and budget of 77k Gaussians per chunk fixed, we replace only the geometry-anchored queries with learnable tokens. This reduces PSNR from 26.09 to 21.94~dB and increases LPIPS from 0.094 to 0.159. To study the output representation, we replace the 4DGS output head with per-frame 3DGS prediction and fine-tune for 100k steps till convergence. Explicit 4D parameterization improves temporal stability and enables direct interpolation and rendering at arbitrary timestamps.}

\section{Conclusion and Limitations}
\label{sec:conclusion}

We presented \method{}, a query-based feed-forward framework that reconstructs continuous 4D Gaussians from sparse multi-view videos. Key-spatiotemporal queries aggregate temporal chunks into a compact, temporally consistent 4D representation, replacing separate per-timestep predictions, and Boundary-Aware Sequential Training ensures compatibility across overlapping chunks for stable long-sequence reconstruction.

\noindent\textbf{Limitations.} \method{} enables efficient feed-forward 4D reconstruction but faces two constraints: limited input resolution and generalization bounds inherent to feed-forward approaches trained on finite multi-view datasets. Future work addressing these resolution and data scalability issues will be crucial for robust real-world volumetric video systems.

\section*{AI Use Statement}
In preparing this manuscript, we used generative AI tools only for recommended-disclosure
tasks such as improving readability and organizing the presentation. We did not use
generative AI tools to generate synthetic datasets, develop theoretical models or
conceptual frameworks, formulate mathematical claims, design or provide feedback on
the methodology or experiments, implement methods, clean or reformat datasets, or
interpret results. All AI-assisted material was reviewed and verified by the authors.
We take responsibility for the final content of this submission.

\bibliographystyle{iclr2027_conference}
\bibliography{references}

@String(TPAMI = {TPAMI (T-PAMI)})

@String(TOG   = {ACM Transactions on Graphics (TOG)})

@String(CVPR  = {Proceedings of the IEEE/CVF Conference on Computer Vision and Pattern Recognition (CVPR)})

@String(ICCV  = {Proceedings of the IEEE International Conference on Computer Vision (ICCV)})

@String(ECCV  = {Proceedings of the European Conference on Computer Vision (ECCV)})

@String(NeurIPS  = {Advances in Neural Information Processing Systems (NeurIPS)})

@String(ICLR  = {Proceedings of the International Conference on Learning Representations (ICLR)})

@String(AAAI  = {Proceedings of the AAAI Conference on Artificial Intelligence (AAAI)})

@string{SIGGRAPH  = {Proceedings of the Annual Conference on Computer Graphics and Interactive Techniques (SIGGRAPH)}}

@string{SIGGRAPHA = {Proceedings of the ACM SIGGRAPH Conference and Exhibition on Computer Graphics and Interactive Techniques in Asia (SIGGRAPH Asia)}}

@article{kerbl3Dgaussians,
  author  = {Kerbl, Bernhard and Kopanas, Georgios and Leimk{\"u}hler, Thomas and Drettakis, George},
  title   = {3D Gaussian Splatting for Real-Time Radiance Field Rendering},
  journal = TOG,
  volume  = {42},
  number  = {4},
  year    = {2023},
}

@inproceedings{charatan23pixelsplat,
  title     = {{pixelSplat: 3D Gaussian Splats from Image Pairs for Scalable Generalizable 3D Reconstruction}},
  author    = {Charatan, David and Li, Sizhe and Tagliasacchi, Andrea and Sitzmann, Vincent},
  booktitle = CVPR,
  year      = {2024}
}

@inproceedings{chen2024mvsplat,
  title     = {{MVSplat: Efficient 3D Gaussian Splatting from Sparse Multi-View Images}},
  author    = {Chen, Yuedong and Xu, Haofei and Zheng, Chuanxia and Zhuang, Bohan and Pollefeys, Marc and Geiger, Andreas and Cham, Tat-Jen and Cai, Jianfei},
  booktitle = ECCV,
  year      = {2024}
}

@inproceedings{xu2024depthsplat,
  title     = {DepthSplat: Connecting Gaussian Splatting and Depth},
  author    = {Xu, Haofei and Peng, Songyou and Wang, Fangjinhua and Blum, Hermann and Barath, Daniel and Geiger, Andreas and Pollefeys, Marc},
  booktitle = CVPR,
  year      = {2025}
}

@inproceedings{zheng2024gpsgaussian,
  title     = {GPS-Gaussian: Generalizable Pixel-wise 3D Gaussian Splatting for Real-time Human Novel View Synthesis},
  author    = {Zheng, Shunyuan and Zhou, Boyao and Shao, Ruizhi and Liu, Boning and Zhang, Shengping and Nie, Liqiang and Liu, Yebin},
  booktitle = CVPR,
  year      = {2024}
}

@inproceedings{gslrm2024,
  author    = {Zhang, Kai and Bi, Sai and Tan, Hao and Xiangli, Yuanbo and Zhao, Nanxuan and Sunkavalli, Kalyan and Xu, Zexiang},
  title     = {GS-LRM: Large Reconstruction Model for 3D Gaussian Splatting},
  booktitle = ECCV,
  year      = {2024}
}

@article{xu2024grm,
  title   = {GRM: Large Gaussian Reconstruction Model for Efficient 3D Reconstruction and Generation},
  author  = {Xu, Yinghao and Shi, Zifan and Yifan, Wang and Chen, Hansheng and Yang, Ceyuan and Peng, Sida and Shen, Yujun and Wetzstein, Gordon},
  journal = {arXiv preprint arXiv:2403.14621},
  year    = {2024}
}

@article{tang2024lgm,
  title={LGM: Large Multi-View Gaussian Model for High-Resolution 3D Content Creation},
  author={Tang, Jiaxiang and Chen, Zhaoxi and Chen, Xiaokang and Wang, Tengfei and Zeng, Gang and Liu, Ziwei},
  journal={arXiv preprint arXiv:2402.05054},
  year={2024}
}

@inproceedings{yang2023gs4d,
  title     = {Real-time Photorealistic Dynamic Scene Representation and Rendering with 4D Gaussian Splatting},
  author    = {Yang, Zeyu and Yang, Hongye and Pan, Zijie and Zhang, Li},
  booktitle = ICLR,
  year      = {2024}
}

@article{xu2024longvolcap,
  author  = {Xu, Zhen and Xu, Yinghao and Yu, Zhiyuan and Peng, Sida and Sun, Jiaming and Bao, Hujun and Zhou, Xiaowei},
  title   = {Representing Long Volumetric Video with Temporal Gaussian Hierarchy},
  journal = TOG,
  volume  = {43},
  number  = {6},
  year    = {2024},
}

@article{wu2026atgs,
  author  = {Wu, Jiahao and Liang, Jie and Hu, Die and Yang, Jiayu and Xiong, Kaiqiang and Li, Xiang and Zheng, Xiaoyun and Wang, Chao and Wang, Ronggang},
  title   = {ATGS: Anchored Temporal Gaussian Splatting for Long Volumetric Video Representation},
  journal = TOG,
  volume  = {45},
  number  = {4},
  year    = {2026},
  doi     = {10.1145/3811306},
}

@inproceedings{cho20264dscaffold,
  author    = {Cho, Woong Oh and Cho, In and Kim, Seoha and Bae, Jeongmin and Uh, Youngjung and Kim, Seon Joo},
  title     = {4D Scaffold Gaussian Splatting with Dynamic-Aware Anchor Growing for Efficient and High-Fidelity Dynamic Scene Reconstruction},
  booktitle = AAAI,
  volume    = {40},
  year      = {2026},
  doi       = {10.1609/aaai.v40i5.37332},
}

@inproceedings{wang2021ibrnet,
  title     = {IBRNet: Learning Multi-View Image-Based Rendering},
  author    = {Wang, Qianqian and Wang, Zhicheng and Genova, Kyle and Srinivasan, Pratul P. and Zhou, Howard and Barron, Jonathan T. and Martin-Brualla, Ricardo and Snavely, Noah and Funkhouser, Thomas},
  booktitle = CVPR,
  year      = {2021}
}

@article{broxton2020immersive,
  title   = {Immersive Light Field Video with a Layered Mesh Representation},
  author  = {Broxton, Michael and Flynn, John and Overbeck, Ryan and Erickson, Daniel and Hedman, Peter and DuVall, Matthew and Dourgarian, Jason and Busch, Jay and Whalen, Matt and Debevec, Paul},
  journal = {ACM Transactions on Graphics},
  volume  = {39},
  number  = {4},
  year    = {2020},
  doi     = {10.1145/3386569.3392485}
}

@inproceedings{lin2022enerf,
  title     = {Efficient Neural Radiance Fields for Interactive Free-viewpoint Video},
  author    = {Lin, Haotong and Peng, Sida and Xu, Zhen and Yan, Yunzhi and Shuai, Qing and Bao, Hujun and Zhou, Xiaowei},
  booktitle = SIGGRAPHA,
  year      = {2022}
}

@inproceedings{lin2023im4d,
  title={High-Fidelity and Real-Time Novel View Synthesis for Dynamic Scenes},
  author={Lin, Haotong and Peng, Sida and Xu, Zhen and Xie, Tao and He, Xingyi and Bao, Hujun and Zhou, Xiaowei},
  booktitle={SIGGRAPH Asia Conference Proceedings},
  year={2023}
}

@inproceedings{ziwen2025llrm,
  title={Long-LRM: Long-sequence Large Reconstruction Model for Wide-coverage Gaussian Splats},
  author={Chen, Ziwen and Tan, Hao and Zhang, Kai and Bi, Sai and Luan, Fujun and Hong, Yicong and Fuxin, Li and Xu, Zexiang},
  booktitle={Proceedings of the IEEE/CVF International Conference on Computer Vision},
  year={2025}
}

@inproceedings{wang2025freetimegs,
  author  = {Wang, Yifan and Yang, Peishan and Xu, Zhen and Sun, Jiaming and Zhang, Zhanhua and Chen, Yong and Bao, Hujun and Peng, Sida and Zhou, Xiaowei},
  title   = {FreeTimeGS: Free Gaussian Primitives at Anytime Anywhere for Dynamic Scene Reconstruction},
  booktitle = CVPR,
  year    = {2025},
}

@inproceedings{ren2024l4gm,
    title={{L4GM: Large 4D Gaussian Reconstruction Model}},
    author={Jiawei Ren and Kevin Xie and Ashkan Mirzaei and Hanxue Liang and Xiaohui Zeng and Karsten Kreis and Ziwei Liu and Antonio Torralba and Sanja Fidler and Seung Wook Kim and Huan Ling},
    booktitle=NeurIPS,
    year={2024}
}

@inproceedings{xu20254dgt,
  title     = {4DGT: Learning a 4D Gaussian Transformer Using Real-World Monocular Videos},
  author    = {Xu, Zhen and Li, Zhengqin and Dong, Zhao and Zhou, Xiaowei and Newcombe, Richard and Lv, Zhaoyang},
  booktitle = {Advances in Neural Information Processing Systems},
  volume    = {38},
  year      = {2025}
}

@inproceedings{lin2025dgslrm,
  title     = {DGS-LRM: Real-Time Deformable 3D Gaussian Reconstruction From Monocular Videos},
  author    = {Lin, Chieh and Lv, Zhaoyang and Wu, Songyin and Xu, Zhen and Nguyen-Phuoc, Thu and Tseng, Hung-Yu and Straub, Julian and Khan, Numair and Xiao, Lei and Yang, Ming-Hsuan and Ren, Yuheng and Newcombe, Richard and Dong, Zhao and Li, Zhengqin},
  booktitle = {Advances in Neural Information Processing Systems},
  volume    = {38},
  year      = {2025}
}

@inproceedings{cheng2023dnarendering,
  title   = {DNA-Rendering: A Diverse Neural Actor Repository for High-Fidelity Human-centric Rendering},
  author  = {Cheng, Wei and Chen, Ruixiang and Yin, Wanqi and Fan, Siming and Chen, Keyu and He, Honglin and Luo, Huiwen and Cai, Zhongang and Wang, Jingbo and Gao, Yang and Yu, Zhengming and Lin, Zhengyu and Ren, Daxuan and Yang, Lei and Liu, Ziwei and Loy, Chen Change and Qian, Chen and Wu, Wayne and Lin, Dahua and Dai, Bo and Lin, Kwan-Yee},
  booktitle = ICCV,
  year    = {2023},
}

@inproceedings{li2022neural3dvideosynthesis,
      title={Neural 3D Video Synthesis from Multi-view Video},
      author={Li, Tianye and Slavcheva, Mira and Zollhoefer, Michael and Green, Simon and Lassner, Christoph and Kim, Changil and Schmidt, Tanner and Lovegrove, Steven and Goesele, Michael and Newcombe, Richard and Lv, Zhaoyang},
      booktitle={Proceedings of the IEEE/CVF Conference on Computer Vision and Pattern Recognition (CVPR)},
      year={2022},
}

@inproceedings{qiu2025lhm,
  title     = {LHM: Large Animatable Human Reconstruction Model for Single Image to 3D in Seconds},
  author    = {Qiu, Lingteng and Gu, Xiaodong and Li, Peihao and Zuo, Qi and Shen, Weichao and Zhang, Junfei and Qiu, Kejie and Yuan, Weihao and Chen, Guanying and Dong, Zilong and Bo, Liefeng},
  booktitle = ICCV,
  year      = {2025},
}

@inproceedings{huang2024vbench,
  title     = {{VBench}: Comprehensive Benchmark Suite for Video Generative Models},
  author    = {Huang, Ziqi and He, Yinan and Yu, Jiashuo and Zhang, Fan and Si, Chenyang and Jiang, Yuming and Zhang, Yuanhan and Wu, Tianxing and Jin, Qingyang and Chanpaisit, Nattapol and Wang, Yaohui and Chen, Xinyuan and Wang, Limin and Lin, Dahua and Qiao, Yu and Liu, Ziwei},
  booktitle = CVPR,
  year      = {2024}
}

@inproceedings{depthanything3,
  title={Depth Anything 3: Recovering the Visual Space from Any Views},
  author={Lin, Haotong and Chen, Sili and Liew, Jun Hao and Chen, Donny Y. and Li, Zhenyu and Zhao, Yang and Peng, Sida and Guo, Hengkai and Zhou, Xiaowei and Shi, Guang and Feng, Jiashi and Kang, Bingyi},
  booktitle = ICLR,
  year={2026}
}

@inproceedings{jin2025diffuman4d,
  title={Diffuman4D: 4D Consistent Human View Synthesis from Sparse-View Videos with Spatio-Temporal Diffusion Models},
  author={Jin, Yudong and Peng, Sida and Wang, Xuan and Xie, Tao and Xu, Zhen and Yang, Yifan and Shen, Yujun and Bao, Hujun and Zhou, Xiaowei},
  booktitle=ICCV,
  year={2025}
}

@inproceedings{ho2020denoisingdiffusionprobabilisticmodels,
      title={Denoising Diffusion Probabilistic Models},
      author={Ho, Jonathan and Jain, Ajay N. and Abbeel, Pieter},
      booktitle={Advances in Neural Information Processing Systems (NeurIPS)},
      year={2020},
}

@inproceedings{li2024stg,
    author    = {Li, Zhan and Chen, Zhang and Li, Zhong and Xu, Yi},
    title     = {Spacetime Gaussian Feature Splatting for Real-Time Dynamic View Synthesis},
    booktitle = CVPR,
    year      = {2024},
}

@inproceedings{kplanes2023,
    title={K-Planes: Explicit Radiance Fields in Space, Time, and Appearance},
    author={Sara Fridovich-Keil and Giacomo Meanti and Frederik Rahbæk Warburg and Benjamin Recht and Angjoo Kanazawa},
    year={2023},
    booktitle=CVPR,
}

@article{Cao2023HEXPLANE,
    author    = {Cao, Ang and Johnson, Justin},
    title     = {HexPlane: A Fast Representation for Dynamic Scenes},
    journal   = CVPR,
    year      = {2023},
    }

@article{peng2023implicit,
  title={Implicit Neural Representations with Structured Latent Codes for Human Body Modeling},
  author={Peng, Sida and Geng, Chen and Zhang, Yuanqing and Xu, Yinghao and Wang, Qianqian and Shuai, Qing and Zhou, Xiaowei and Bao, Hujun},
  journal={TPAMI},
  year={2023},
  publisher={IEEE}
}

@article{park2021nerfies,
  author    = {Park, Keunhong and Sinha, Utkarsh and Barron, Jonathan T. and Bouaziz, Sofien and Goldman, Dan B and Seitz, Steven M. and Martin-Brualla, Ricardo},
  title     = {Nerfies: Deformable Neural Radiance Fields},
  journal   = ICCV,
  year      = {2021},
}

@article{park2021hypernerf,
  author = {Park, Keunhong and Sinha, Utkarsh and Hedman, Peter and Barron, Jonathan T. and Bouaziz, Sofien and Goldman, Dan B and Martin-Brualla, Ricardo and Seitz, Steven M.},
  title = {HyperNeRF: A Higher-Dimensional Representation for Topologically Varying Neural Radiance Fields},
  journal = TOG,
  publisher = {ACM},
  volume = {40},
  number = {6},
  year = {2021},
}

@InProceedings{Wu_2024_CVPR,
    author    = {Wu, Guanjun and Yi, Taoran and Fang, Jiemin and Xie, Lingxi and Zhang, Xiaopeng and Wei, Wei and Liu, Wenyu and Tian, Qi and Wang, Xinggang},
    title     = {4D Gaussian Splatting for Real-Time Dynamic Scene Rendering},
    booktitle = CVPR,
    month     = {June},
    year      = {2024},
    pages     = {20310-20320}
}

@inproceedings{dauphin2017languagemodelinggatedconvolutional,
      title={Language Modeling with Gated Convolutional Networks},
      author={Dauphin, Yann N. and Fan, Angela and Auli, Michael and Grangier, David},
      booktitle={Proceedings of the 34th International Conference on Machine Learning},
      year={2017},
}

@inproceedings{guo2026pointsplat,
  title={PointSplat: Compact Gaussian Splatting via Human-Centric Prediction},
  author={Guo, Yujie and Jin, Yudong and Qiu, Lingteng and Shen, Zehong and Xu, Zhen and Zhang, Jing and Shen, Xianchao and Bao, Hujun and Peng, Sida and Zhou, Xiaowei},
  booktitle={Computer Vision -- ECCV 2026},
  pages={615--632},
  publisher={Springer},
  year={2026},
  doi={10.1007/978-3-032-37016-7_33}
}

@inproceedings{loshchilov2019decoupledweightdecayregularization,
      title={Decoupled Weight Decay Regularization},
      author={Loshchilov, Ilya and Hutter, Frank},
      booktitle={International Conference on Learning Representations (ICLR)},
      year={2019},
      eprint={1711.05101},
      archivePrefix={arXiv},
      primaryClass={cs.LG},
      url={https://arxiv.org/abs/1711.05101},
}

@article{zheng2024birefnet,
  title={Bilateral Reference for High-Resolution Dichotomous Image Segmentation},
  author={Zheng, Peng and Gao, Dehong and Fan, Deng-Ping and Liu, Li and Laaksonen, Jorma and Ouyang, Wanli and Sebe, Nicu},
  journal={CAAI Artificial Intelligence Research},
  volume = {3},
  pages = {9150038},
  year={2024}
}

@inproceedings{ren2026tokengs,
  title={TokenGS: Decoupling 3D Gaussian Prediction from Pixels with Learnable Tokens},
  author={Ren, Jiawei and Tyszkiewicz, Michal Jan and Huang, Jiahui and Gojcic, Zan},
  booktitle={Proceedings of the IEEE/CVF Conference on Computer Vision and Pattern Recognition},
  pages={15365--15375},
  year={2026}
}

@inproceedings{zhang2026anchorsplat,
  title={AnchorSplat: Feed-Forward 3D Gaussian Splatting With 3D Geometric Priors},
  author={Zhang, Xiaoxue and Zheng, Xiaoxu and Yin, Yixuan and Zhao, Tiao and Tang, Kaihua and Mi, Michael Bi and Xu, Zhan and Chen, Dave Zhenyu},
  booktitle={Proceedings of the IEEE/CVF Conference on Computer Vision and Pattern Recognition},
  year={2026}
}

@inproceedings{an2026c3g,
  title={C3G: Learning Compact 3D Representations with 2K Gaussians},
  author={An, Honggyu and Jung, Jaewoo and Kim, Mungyeom and Kim, Chaehyun and Jeon, Minkyeong and Han, Jisang and Fukuda, Kazumi and Narihira, Takuya and Ko, Hyunah and Kim, Junsu and Hong, Sunghwan and Mitsufuji, Yuki and Kim, Seungryong},
  booktitle={Proceedings of the IEEE/CVF Conference on Computer Vision and Pattern Recognition},
  year={2026}
}

\clearpage
\appendix
\section{Supplementary Material}\label{sec:supp_ablation}
\suppressfloats[t]

\subsection{Additional Qualitative Results}

\begin{figure}
    \centering
    \includegraphics[width=0.95\linewidth]{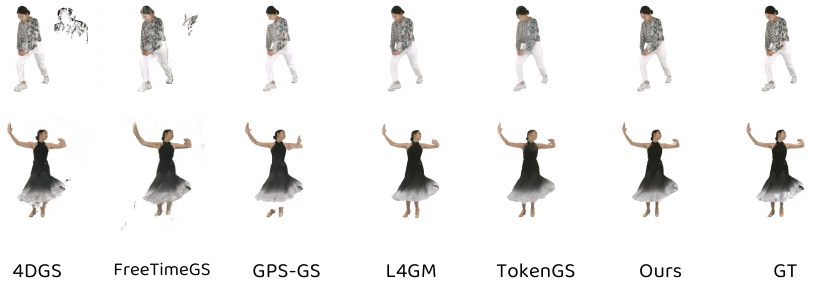}
    \caption{\textbf{More qualitative comparisons on the DNA-Rendering dynamic region.}}
    \label{fig:supp_comparison_dna}
\end{figure}

\begin{figure}
    \centering
    \includegraphics[width=0.95\linewidth]{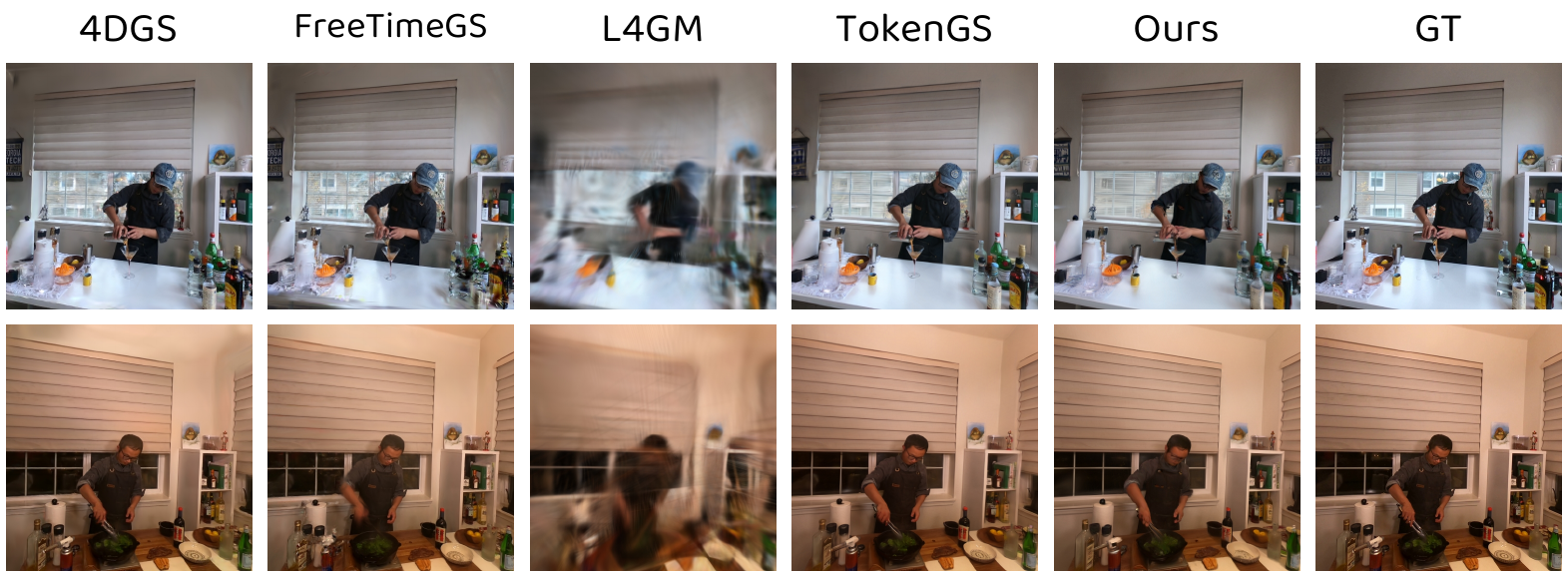}
    \caption{\textbf{More qualitative comparisons on Neural3DV.}
    We show visual results on general dynamic scenes under 8-view inputs.
    Our method achieves competitive rendering quality relative to existing methods while reducing computational overhead and reconstruction time per frame.}
    \label{fig:supp_comparison_n3dv}
\end{figure}

\fref{fig:supp_comparison_dna}~provides additional masked dynamic-region comparisons on DNA-Rendering, where \method{} better preserves subject contours and local appearance details under sparse views. \fref{fig:supp_comparison_n3dv}~shows full-image results on Neural3DV, confirming coherent subject appearance and scene structure on general dynamic scenes.

\subsection{Additional Implementation and Training Details}
\label{sec:supp_implementation}
The encoder is initialized with DA3-B and projects its multi-scale features to 1024 hidden dimensions. The visual-hull grid resolution is $0.003$, and points are voxelized with a voxel size of $0.006$. We set the velocity range to $0.5$ for the foreground head and $0.005$ for the background head.

Stage~1 samples 8 context views spanning 4 frames and trains for 200k steps. Stage~2 applies BAST to $M=3$ consecutive chunks with one-frame overlap between neighboring chunks, corresponding to 10 frames per batch, for 100k steps; the DA3 encoder is frozen and the 4DGS decoder is updated. We use $\lambda_1=1.0$ and $\lambda_{lpips}=0.8$ throughout and $\lambda_{\mathrm{BAST}}=1.0$ in Stage~2, with the AdamW~\cite{loshchilov2019decoupledweightdecayregularization} optimizer, a learning rate of $1\times10^{-4}$, and a total batch size of 32 on 32 NVIDIA H20 GPUs.

At test time, sequential inference processes a long sequence chunk by chunk with window length $W=4$, overlap $O=1$, and stride $S=3$. Each chunk renders the frames it covers, and the shared boundary frame is rendered by the earlier chunk; this hard handoff uses neither image-space blending nor primitive merging. We run optional TTO for 120 iterations with a learning rate of $1\times10^{-3}$.

\subsection{Additional Architecture Details}
\label{sec:supp_architecture}

Background queries are sampled from the DA3 depth maps at the first timestep $t_{\mathrm{bg}}=1$ of each chunk, so regions that are occluded initially but become disoccluded later lack direct query support. The short temporal window ($T=4$) bounds the extent of such disocclusion, and the residual offsets predicted relative to query anchors allow nearby background primitives to adjust to small newly visible regions. Pooling background depth maps across chunk timesteps could further improve geometric completeness at the cost of additional queries.

\subsection{Analysis of Boundary-Aware Sequential Training}

\begin{figure*}[t]
    \centering
    \includegraphics[width=0.99\textwidth]{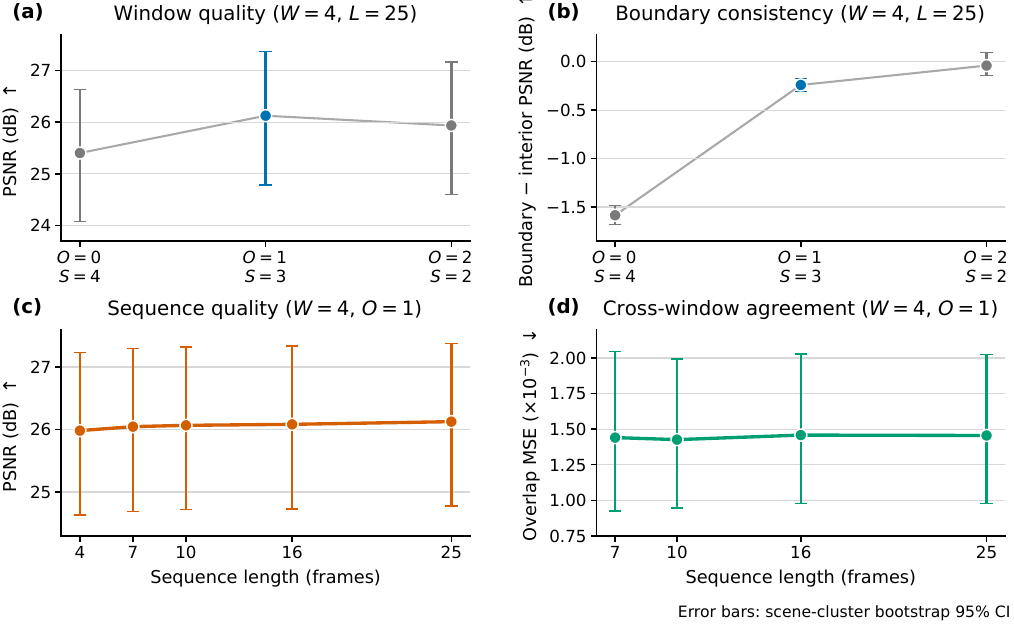}
    \caption{\textbf{Analysis of Boundary-Aware Sequential Training.} (a--b) For a four-frame window at sequence length 25, one-frame overlap gives the highest mean PSNR and reduces the boundary penalty. (c--d) Under the default $W=4$, $O=1$, $S=3$ setting, reconstruction quality and cross-window agreement remain stable as sequence length increases. Error bars show scene-cluster bootstrap 95\% confidence intervals.}
    \label{fig:supp_bast_analysis}
\end{figure*}

While \tref{tab:ablation}~shows the overall benefit of BAST, we analyze its boundary behavior on the DNA-Rendering test set using the same evaluation protocol as \sref{sec:dynamic_only_rendering}. We denote the window length, overlap, and stride by $W$, $O$, and $S$, respectively, and compute 95\% confidence intervals using 10,000 scene-cluster bootstrap samples. All configurations in \fref{fig:supp_bast_analysis}(a--b) are evaluated with the same BAST-trained model by only changing the inference-time overlap and stride; no separate models are trained per configuration.

With window length $W$ and stride $S$, chunk $j$ covers frames $[jS+1, jS+W]$; we call frame $f$ a boundary frame if it is covered by two consecutive chunks ($f=jS+W$ for some chunk $j$), and an interior frame otherwise. Following the hard-handoff inference protocol, boundary PSNR is computed on boundary frames using the earlier chunk's rendering, and the boundary-minus-interior gap subtracts the mean interior PSNR from the mean boundary PSNR. Overlap MSE is the mean squared error between the two chunks' renderings of each boundary frame.

\Fref{fig:supp_bast_analysis} shows that removing overlap at $W=4$ gives a $-1.586$~dB boundary-minus-interior PSNR gap, whereas one-frame overlap reduces this gap to $-0.241$~dB and gives the highest mean PSNR of 26.126~dB. Two-frame overlap narrows the gap to $-0.040$~dB, but does not improve mean PSNR and reduces the stride from 3 to 2; this supports the one-frame setting as a trade-off between reconstruction quality and redundant computation. With this setting, mean PSNR remains near 26~dB from 4 to 25 frames, while overlap MSE stays within $0.001426$--$0.001458$ from 7 to 25 frames. Because each chunk is predicted independently from its own input frames and no recurrent state is propagated across chunks, cross-window disagreement should not accumulate with sequence length. The near-constant overlap MSE from 7 to 25 frames supports this.

\subsection{Runtime Reporting}
\label{sec:runtime}

Time/frame in \tref{tab:dna_dynamic_only_quality} and \tref{tab:full_image_quality} denotes reconstruction latency per frame: for each sequence, we divide the total wall-clock time required for reconstruction by its number of frames. For \method{}, this includes the full feed-forward pipeline, i.e., DA3 feature and depth extraction, query construction, and decoding. For optimization-based baselines, it denotes the per-scene optimization time amortized over the sequence frames, not the rendering frame rate after reconstruction; once fitted, explicit Gaussian rasterizers render at interactive speeds.

\subsection{Robustness to Geometric Priors}
\begin{table}[t]
\caption{\textbf{Robustness to geometry-prior perturbations.} We use the same full-image DNA-Rendering protocol as \tref{tab:full_image_quality}. Representative perturbations are reported here; \fref{fig:supp_robustness}~shows the complete sweep.}
\label{tab:robustness}
\centering
\small
\begin{tabular}{@{}lcccc@{}}
\toprule
Setting & PSNR $\uparrow$ & SSIM $\uparrow$ & LPIPS $\downarrow$ & Flickering $\uparrow$ \\
\midrule
Clean geometry & \textbf{24.08} & \textbf{0.825} & \textbf{0.308} & 99.44 \\
DA3 depth noise ($2\%$) & 22.24 & 0.810 & 0.341 & 99.44 \\
Context pose ($0.5^\circ$, $0.5\%$) & 22.00 & 0.794 & 0.336 & \textbf{99.47} \\
Mask boundary noise ($4$ px) & 23.06 & 0.809 & 0.327 & 99.46 \\
\bottomrule
\end{tabular}
\end{table}

\begin{figure*}[t]
    \centering
    \includegraphics[width=0.99\textwidth]{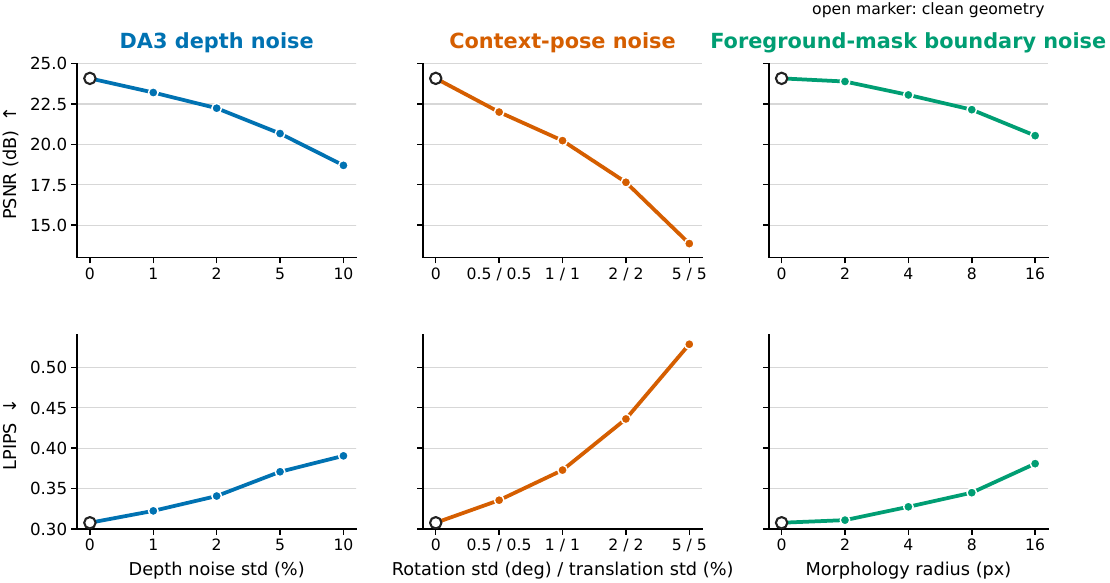}
    \caption{\textbf{Robustness to geometry-prior perturbations.} We perturb one input prior at a time while keeping the sparse-view reconstruction and evaluation protocol fixed. The open marker denotes clean geometry. Quality degrades monotonically as the perturbation magnitude increases; camera-pose errors cause the largest degradation, whereas moderate mask-boundary noise has a smaller effect.}
    \label{fig:supp_robustness}
\end{figure*}

We use the same full-image DNA-Rendering protocol as \tref{tab:full_image_quality}: 8 input views at $512\times512$ resolution and full-frame metrics, without TTO. Holding all other inputs fixed, we perturb aligned DA3 depth before unprojection, context poses with local SE(3) noise, or context-mask boundaries with random dilation or erosion. Each factor shares the same random seed.

\tref{tab:robustness}~reports representative perturbations and \fref{fig:supp_robustness}~shows the full sweep. Moderate depth and mask noise retain 22.24 and 23.06~dB PSNR, respectively, versus 24.08~dB with clean geometry, and change Flickering by at most 0.02 points. Pose noise has a larger effect: $0.5^\circ/0.5\%$ noise reduces PSNR to 22.00~dB. All spatial metrics decline with stronger perturbations, particularly for pose noise, showing that calibrated context geometry remains important. The Flickering score changes little across perturbations. Optical-flow-based flickering metrics can remain stable or increase slightly when reconstructions lose high-frequency detail and become smoother, so this stability does not imply that temporal modeling is unaffected.

\subsection{{Cross-dataset Generalization}}
\label{sec:supp_cross_dataset}
\begin{figure}[!htbp]
\centering
\includegraphics[width=\textwidth]{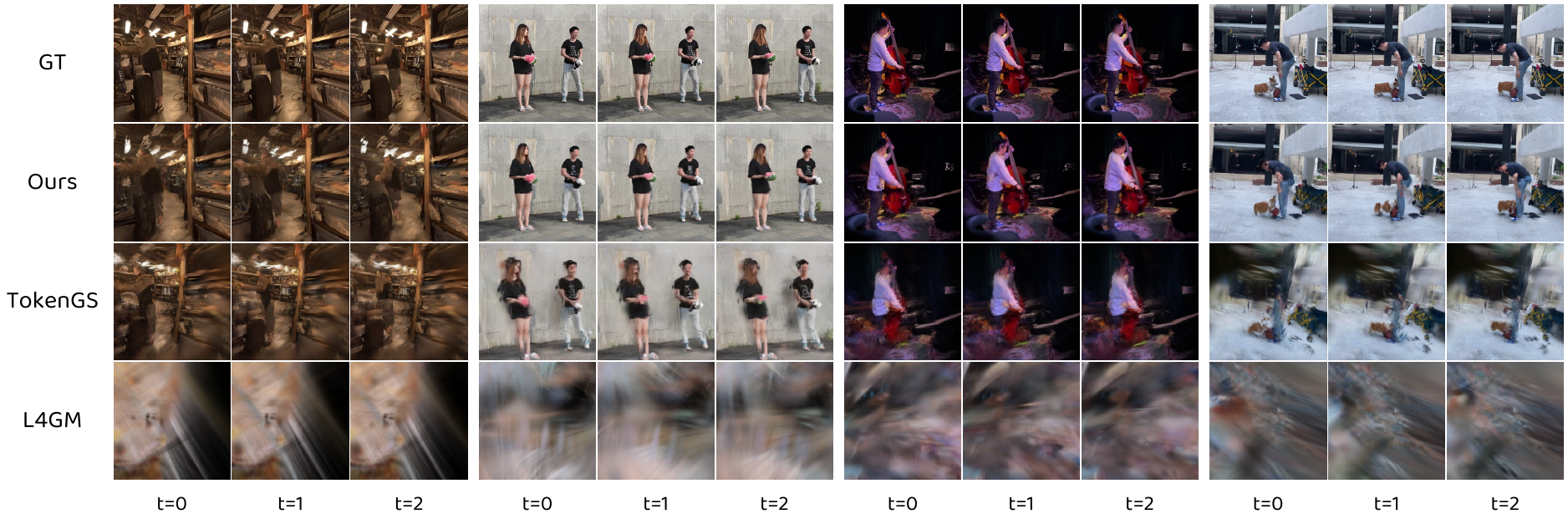}
\caption{{\textbf{Qualitative cross-dataset comparisons.} Rows show ground truth, Ours, TokenGS, and L4GM; each group shows three timestamps for a scene.}}
\label{fig:supp_cross_dataset}
\end{figure}

{We evaluate cross-dataset generalization on SelfCap~\citep{wang2025freetimegs}, Google Immersive~\citep{broxton2020immersive}, and ENeRF-Outdoor~\citep{lin2022enerf}. For each scene, all methods use the same protocol, with 24 frames and 8 input views per frame and the remaining views as targets. \Tref{tab:supp_cross_dataset} reports PSNR, LPIPS, and SSIM, and \fref{fig:supp_cross_dataset} shows qualitative comparisons. Our method outperforms both baselines on all three metrics across the three datasets.}

\begin{table}[!htbp]
\centering
\caption{\textbf{Cross-dataset generalization.} All methods use the same inputs and target views for each sample.}
\label{tab:supp_cross_dataset}
\setlength{\tabcolsep}{4pt}
\resizebox{\textwidth}{!}{%
\begin{tabular}{lccccccccc}
\toprule
& \multicolumn{3}{c}{SelfCap} & \multicolumn{3}{c}{Google Immersive} & \multicolumn{3}{c}{ENeRF-Outdoor} \\
\cmidrule(lr){2-4}\cmidrule(lr){5-7}\cmidrule(lr){8-10}
Method & PSNR $\uparrow$ & LPIPS $\downarrow$ & SSIM $\uparrow$ & PSNR $\uparrow$ & LPIPS $\downarrow$ & SSIM $\uparrow$ & PSNR $\uparrow$ & LPIPS $\downarrow$ & SSIM $\uparrow$ \\
\midrule
Ours    & \textbf{20.02} & \textbf{0.373} & \textbf{0.646} & \textbf{16.00} & \textbf{0.575} & \textbf{0.483} & \textbf{21.37} & \textbf{0.411} & \textbf{0.419} \\
TokenGS & 13.74 & 0.619 & 0.480 & 12.45 & 0.675 & 0.425 & 15.09 & 0.670 & 0.357 \\
L4GM    & 10.75 & 0.772 & 0.403 &  9.61 & 0.753 & 0.244 & 10.20 & 0.830 & 0.326 \\
\bottomrule
\end{tabular}%
}
\end{table}

\subsection{{Additional Temporal Consistency Evaluation}}
\label{sec:supp_temporal_metrics}
{We additionally report ground-truth-relative temporal errors on the DNA-Rendering foreground. Given rendered frames $\hat I_t$ and ground-truth frames $I_t$, $E_{\delta}=\operatorname{mean}|(\hat I_{t+1}-\hat I_t)-(I_{t+1}-I_t)|$ measures the discrepancy between adjacent-frame changes; $E_{\mathrm{mc}}$ is the motion-compensated reconstruction error defined in \sref{sec:experimental_setup}. Both metrics are lower when the temporal errors are smaller. We use fixed novel views per scene for temporal evaluation. For Temporal Flickering, we compute differences within the mask across the complete rendered sequence for each novel view.}

{\Tref{tab:supp_temporal_full} reports full-sequence $E_{\delta}$ together with PSNR and $E_{\mathrm{mc}}$. For chunk transitions, we select consecutive frames in the final rendered sequence whose source chunks differ and evaluate the two temporal errors on these pairs (\tref{tab:supp_temporal_transition}). Our method achieves lower temporal errors than the compared methods in both evaluations, and BAST reduces both errors relative to fine-tuning without the BAST loss.}

\begin{table}[!htbp]
\centering
\begin{minipage}[t]{0.46\linewidth}
\centering
\caption{\textbf{Full-sequence temporal errors} on the DNA-Rendering foreground.}
\label{tab:supp_temporal_full}
\setlength{\tabcolsep}{3pt}
\begin{tabular}{lccc}
\toprule
Method & PSNR $\uparrow$ & $E_{\delta}\downarrow$ & $E_{\mathrm{mc}}\downarrow$ \\
\midrule
Ours & 26.09 & \textbf{0.0639} & \textbf{0.0250} \\
Ours w/o BAST & 24.68 & 0.0681 & 0.0299 \\
TokenGS & 23.90 & 0.0685 & 0.0422 \\
L4GM & 20.22 & 0.0904 & 0.0399 \\
PointSplat & \textbf{26.98} & 0.0660 & 0.0280 \\
GPS-Gaussian & 22.35 & 0.0700 & 0.0278 \\
FreeTimeGS & 21.88 & 0.0742 & 0.0355 \\
4DGS & 20.41 & 0.0798 & 0.0438 \\
\bottomrule
\end{tabular}
\end{minipage}\hfill
\begin{minipage}[t]{0.46\linewidth}
\centering
\caption{\textbf{Temporal errors at actual chunk transitions.}}
\label{tab:supp_temporal_transition}
\begin{tabular}{lcc}
\toprule
Method & $E_{\delta}\downarrow$ & $E_{\mathrm{mc}}\downarrow$ \\
\midrule
Ours & \textbf{0.0695} & \textbf{0.0326} \\
Ours w/o BAST & 0.0745 & 0.0356 \\
TokenGS & 0.0773 & 0.0503 \\
L4GM & 0.1061 & 0.0592 \\
\bottomrule
\end{tabular}
\end{minipage}
\end{table}

{We also evaluate intermediate timestamps by using inputs at $t+[0,2,4,6]$ and rendering the held-out timestamps $t+[1,3,5]$ (\tref{tab:supp_temporal_intermediate}). BAST improves intermediate-timestamp reconstruction compared with fine-tuning without the BAST loss. For the no-motion baseline, we render the same 4D prediction at the preceding input times $t+[0,2,4]$ and compare these renderings with the corresponding held-out frames at $t+[1,3,5]$ in the same target view. Rendering at the held-out times instead improves PSNR by 2.38~dB (21.65 to 24.03~dB).}

\begin{table}[!htbp]
\centering
\caption{\textbf{Intermediate-timestamp reconstruction} on the DNA-Rendering foreground.}
\label{tab:supp_temporal_intermediate}
\begin{tabular}{lccc}
\toprule
Method & PSNR $\uparrow$ & LPIPS $\downarrow$ & SSIM $\uparrow$ \\
\midrule
Ours & \textbf{24.03} & \textbf{0.130} & \textbf{0.818} \\
Ours w/o BAST & 23.71 & 0.142 & 0.813 \\
Ours, no-motion baseline & 21.65 & 0.153 & 0.776 \\
\bottomrule
\end{tabular}
\end{table}

\subsection{{Long-sequence Evaluation}}
\label{sec:supp_long_sequences}
{Using the same model, we evaluate 25--150-frame DNA-Rendering prefixes with four-frame windows and one-frame overlap. Metrics are evaluated using the same protocol as in \Tref{tab:dna_dynamic_only_quality}. \Tref{tab:supp_long_quality} and \tref{tab:supp_long_cost} report the results: PSNR remains near 26~dB as overlap MSE increases from 0.00137 to 0.00252.}

\begin{table}[!htbp]
\centering
\caption{\textbf{Quality and temporal errors at different sequence lengths.}}
\label{tab:supp_long_quality}
\setlength{\tabcolsep}{4pt}
\begin{tabular}{ccccccc}
\toprule
Length (frames) & PSNR $\uparrow$ & LPIPS $\downarrow$ & SSIM $\uparrow$ & $E_{\delta}\downarrow$ & $E_{\mathrm{mc}}\downarrow$ & Overlap MSE $\downarrow$ \\
\midrule
25  & 25.97 & 0.105 & 0.845 & \textbf{0.01897} & \textbf{0.0121} & \textbf{0.00137} \\
50  & \textbf{26.01} & 0.102 & 0.850 & 0.04316 & 0.0191 & 0.00201 \\
100 & 25.98 & \textbf{0.100} & 0.853 & 0.05859 & 0.0236 & 0.00240 \\
150 & 25.99 & \textbf{0.100} & \textbf{0.854} & 0.06251 & 0.0249 & 0.00252 \\
\bottomrule
\end{tabular}
\end{table}

\begin{table}[!htbp]
\centering
\caption{\textbf{Resource usage at different sequence lengths.} Representation size is reported in decimal MB.}
\label{tab:supp_long_cost}
\setlength{\tabcolsep}{4pt}
\resizebox{\textwidth}{!}{%
\begin{tabular}{ccccc}
\toprule
Length (frames) & Total time (ms/sequence) & Time (ms/frame) & Peak memory (GiB) & Representation size (MB/sequence) \\
\midrule
25  & \textbf{5,952.33}  & \textbf{238.09} & \textbf{11.80} & \textbf{54.27} \\
50  & 12,899.94 & 258.00 & 11.90 & 121.24 \\
100 & 25,403.70 & 254.04 & 11.94 & 245.71 \\
150 & 38,644.02 & 257.63 & 11.97 & 376.61 \\
\bottomrule
\end{tabular}%
}
\end{table}

\end{document}